\documentclass[letterpaper]{article} % DO NOT CHANGE THIS
\usepackage{aaai2027}  % DO NOT CHANGE THIS
\usepackage[hyphens]{url}  % DO NOT CHANGE THIS
\usepackage{graphicx} % DO NOT CHANGE THIS
\usepackage{natbib}  % DO NOT CHANGE THIS AND DO NOT ADD ANY OPTIONS TO IT
\usepackage{caption} % DO NOT CHANGE THIS AND DO NOT ADD ANY OPTIONS TO IT
\usepackage{algorithm}
\usepackage{algorithmic}
\usepackage{amsmath}
\usepackage{amssymb}
\usepackage{booktabs}
\usepackage{newfloat}
\usepackage{listings}
\DeclareCaptionStyle{ruled}{labelfont=normalfont,labelsep=colon,strut=off} % DO NOT CHANGE THIS
\floatstyle{ruled}
\newfloat{listing}{tb}{lst}{}
\floatname{listing}{Listing}

\title{PMD: Plan Memory Diffuser for Preference Offline Planning}
\author{
    Yao Zhang\textsuperscript{\rm 1, 2},
    Xingyue Li\textsuperscript{\rm 3},
    Jing Zhang\textsuperscript{\rm 3}\corresponding
}

\affiliations{
    \textsuperscript{\rm 1}Northwestern Polytechnical University, Xi'an, Shaanxi, China\\
    \textsuperscript{\rm 2}State Key Laboratory of Integrated Services Networks, Xidian University, Xi'an 710071, China\\
    \textsuperscript{\rm 3}Xi'an University of Science and Technology, Xi'an, Shaanxi, China\\
    yaozh.g@nwpu.edu.cn,
    25208208119@stu.xust.edu.cn,
    zhangjing21@xust.edu.cn
}

\begin{document}

\maketitle

\begin{abstract}
Diffusion-based planners model complete state--action trajectories as a diffusion process and generate long-horizon plans through iterative denoising, offering a natural substrate for preference-aligned offline decision making. Existing methods typically embed preference information during training or conditional generation. As a result, adapting a planner to new preference objectives requires retraining. Unconstrained preference guidance can push generated trajectories outside the support of the offline dataset, leading to degraded task performance.
We propose Plan Memory Diffuser (PMD), which moves preference alignment from training time to inference time by injecting gradient guidance into the reverse denoising process of a frozen pretrained planner. PMD comprises two plug-and-play components: Dynamic Memory Guidance (DMG), which retrieves high-quality historical trajectories from an online-updated memory bank and constructs a memory gradient that keeps candidate trajectories within the data-supported region, and Preference Diffusion Planning (PDP), which steers sampling toward preferred behaviors through gradients of a preference reward model learned from rule-derived pairwise comparisons. On three mainstream benchmarks, HalfCheetah, Walker2d, and Maze2D, PMD achieves the highest average Normalized Score and Preference Score among the compared methods, demonstrating that trajectory-level preference alignment and task performance can be jointly attained without retraining the trajectory generator.

\end{abstract}


\section{Introduction}

Offline reinforcement learning enables agents to acquire decision-making policies from pre-collected experience without further environment interaction, and has become a standard paradigm in domains such as robot control and autonomous driving \cite{Levine2020OfflineRL}. A fundamental obstacle to its practical deployment, however, is that the task reward alone rarely captures how a trajectory should be executed: Properties such as motion smoothness and behavioral style are difficult to express through manually designed numerical reward functions, which makes pairwise trajectory comparisons a practical vehicle for conveying such preferences \cite{Christiano2017DeepRL,Ibarz2018RewardLF,Palan2019LearningRF,Lee2021BPrefBP}. 
% In this work, preferences are instantiated as physics-inspired, rule-derived scores constructed from pairwise comparisons of offline trajectory segments. 
Meanwhile, diffusion-based planners model complete state--action trajectories as a diffusion process and plan through iterative denoising \cite{Janner2022PlanningWD}, and their sampling procedure naturally admits guidance by differentiable objectives. This combination raises a key question: Can a pretrained offline planner be aligned with trajectory-level preferences at inference time, without retraining the generative model and without leaving the support of the offline data?
\begin{figure}[t]
    \centering
    \includegraphics[width=\columnwidth]{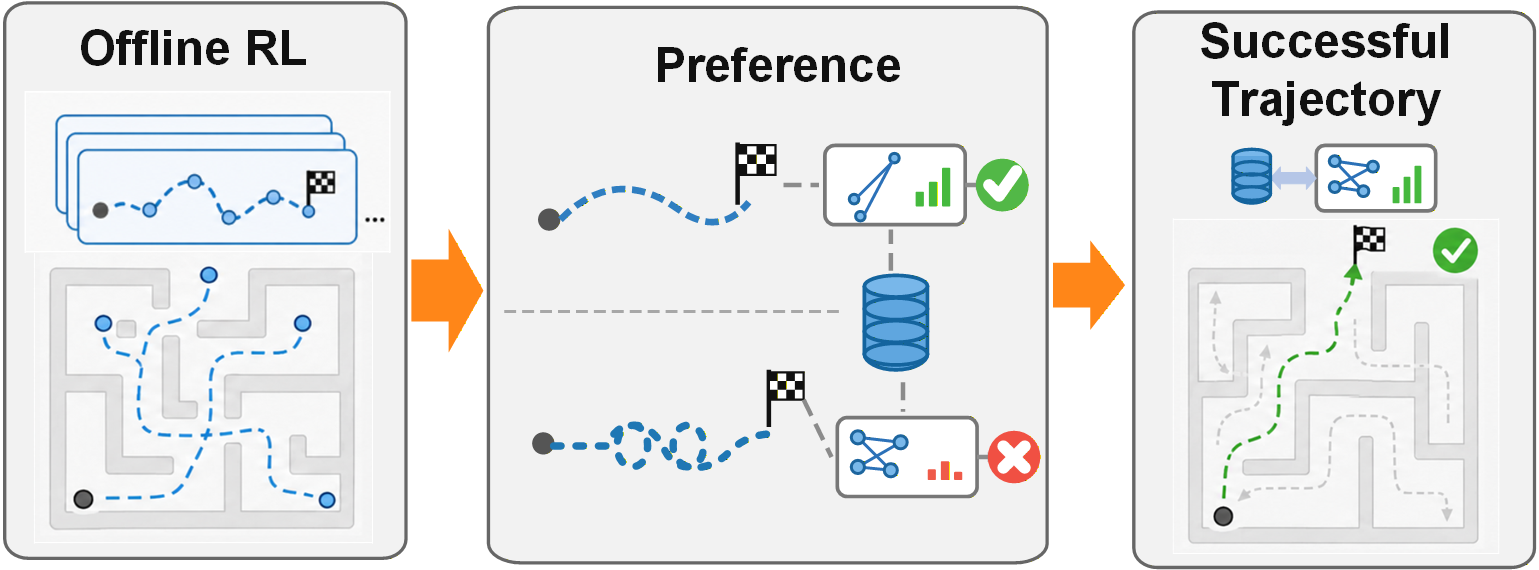}
    \caption{Overview of the proposed PMD framework.}
    \label{intr}
\end{figure}

Existing approaches incorporate preference information mainly through two routes. The first learns a scalar reward model from trajectory comparisons and then optimizes a policy against the learned reward \cite{Shin2023BenchmarksAA}; compressing trajectory-level comparisons into a scalar supervision signal, however, separates preference modeling from policy optimization and may induce an information bottleneck \cite{Kang2023BeyondRO}. The second embeds pairwise preference relations directly into trajectory-generation models; Flow-to-Better, for instance, trains a conditional diffusion model to generate a more preferred trajectory conditioned on a less preferred one \cite{Zhang2024FlowTB}. Since preference relations are embedded during model training, adapting such models to substantially different preference objectives usually requires retraining or fine-tuning the generative model, which limits the reusability of a pretrained planner.

Answering this question requires addressing two challenges of inference-time preference guidance in diffusion-based trajectory planning. First, unconstrained preference gradients may push sampled trajectories beyond the support of the offline dataset, degrading feasibility and task performance \cite{Kumar2020ConservativeQF}; a data-supported prior is therefore needed to regularize preference optimization toward reliable, high-quality behaviors. Second, task and preference gradients may differ substantially in magnitude and direction \cite{Yu2020GradientSF,NEURIPS2021_9d27fdf2}, and combining them directly may cause unstable updates or objective dominance; the guidance signals should thus be controlled independently before fusion, and candidate trajectories should be evaluated by both task value and preference reward. 

To address these challenges, we augment a pretrained diffusion planner with two external guidance signals during reverse denoising: a memory gradient constructed from high-quality historical trajectories and a preference gradient computed from a learned preference reward model, as illustrated in Figure~\ref{intr}. Recent work has explored more efficient offline preference learning by reducing or eliminating explicit reward learning \cite{Hejna2023InversePL}. We decouple preference modeling from trajectory generation, only a preference reward model is trained for the target objective, while the trajectory generator and task value network remain frozen; a single pretrained planner accommodates the objective through guidance at inference time.
Our contributions are summarized as follows:
\begin{itemize}
    \item We propose Plan Memory Diffuser (PMD), an inference-time framework that jointly incorporates task objectives, historical experience, and trajectory-level preferences into the reverse denoising process of a pretrained diffusion planner, without modifying the planner or its training procedure.
    \item We develop two complementary modules: Dynamic Memory Guidance (DMG), which retrieves high-quality historical trajectories and constructs a memory gradient that regularizes generation toward data-supported behaviors, and Preference Diffusion Planning (PDP), which steers sampling toward preferred behaviors through gradients of a learned preference reward model.
    \item Experiments on HalfCheetah, Walker2d, and Maze2D demonstrate that PMD achieves the highest average Normalized Score and Preference Score among the compared methods, maintaining a stable balance between task performance and preference alignment.
\end{itemize}

\section{Related Work}

\subsection{Diffusion-Based Offline Trajectory Planning}

Diffuser models complete state--action trajectories as a diffusion
process and plans through iterative denoising \cite{Janner2022PlanningWD}. Subsequent work introduces safety
constraints, return conditioning, diffusion-based policies, and
hierarchical planning \cite{xiao2024safediffuser,Ajay2022IsCG,Wang2022DiffusionPA,
Li2023HierarchicalDF}, and a parallel line of research employs
diffusion models for trajectory synthesis, stitching, and
offline-data augmentation \cite{Liang2023AdaptDiffuserDM,pmlr-v235-li24bf, NEURIPS2024_67ea314d}. These methods demonstrate the effectiveness of diffusion models in trajectory generation, conditional control, and policy optimization, but they primarily optimize task objectives rather than trajectory-level preferences.
Diffusion-QL \cite{Wang2022DiffusionPA} and LDGC \cite{venkatraman2024reasoning} focus on diffusion policy learning and goal conditioned latent diffusion, respectively. Our evaluation focuses on different mechanisms of preference alignment, including posterior reranking and guidance during denoising. Comparisons with these two methods remain an important direction for future work.

\subsection{Offline Preference Learning}
Pairwise trajectory preferences provide an accessible way to express
complex behavioral objectives without requiring absolute reward scores \cite{Sadigh2017ActivePL,Lee2021PEBBLEFI,Christiano2017DeepRL}. PEBBLE \cite{Lee2021PEBBLEFI} learns a reward model from active trajectory comparisons and relabels past experience, SURF
\cite{Park2022SURFSR} reduces the demand for manual preference labels, and Preference Transformer \cite{Kim2023PreferenceTM} models non-Markovian preferences through attention over trajectory segments. However, compressing trajectory-level preferences into scalar rewards may create an information bottleneck \cite{Kang2023BeyondRO}. Flow-to-Better \cite{Zhang2024FlowTB} instead preserves the pairwise structure by generating a preferred trajectory conditioned on a less preferred one. In offline settings, excessive reward optimization may extrapolate beyond the offline data support and degrade task quality
\cite{Gao2022ScalingLF,Fujimoto2018OffPolicyDR}, motivating data-likelihood or uncertainty constraints \cite{Suh2023FightingUW}. These limitations motivate an inference-time framework that reuses a pretrained planner while balancing preference alignment and task performance. \subsection{Diffusion Guidance and Experience Memory}
AlignDiff learns trajectory-level attributes from pairwise feedback and trains an attribute-conditioned diffusion planner
\cite{Dong2023AlignDiffAD}, but extending it to new attributes may
require additional annotation and retraining. Alternatively, external differentiable objectives can guide a pretrained diffusion model at inference time \cite{Bansal2023UniversalGuidance}, although unconstrained gradients may disrupt the pretrained data distribution; Manifold Preserving Guided Diffusion constrains such updates to preserve the data manifold \cite{He2023ManifoldPG}. Retrieval-augmented RL instead uses past experience as decision context rather than differentiable guidance \cite{Goyal2022RetrievalAugmentedRL}. PMD combines these ideas: it constructs memory gradients from high-quality historical trajectories and applies them jointly with task and preference guidance at inference time.

\section{System Model}
\subsection{Problem Setting}
We consider sequential decision making in a Markov decision process
(MDP) $(\mathcal{S},\mathcal{A},\mathcal{P},r,\gamma_d)$, with state space $\mathcal{S}$, action space $\mathcal{A}$, transition dynamics $P$, reward function $r$, and discount factor $\gamma_d$. In the offline setting, the agent cannot interact with the environment and must plan solely from a static dataset collected by expert or mixed behavior policies. To endow the planner with trajectory-level preferences, each trajectory segment is annotated with a rule-derived preference score during data preprocessing, yielding the augmented dataset as:
\begin{equation}
\mathcal{D}=\{(\tau_i,r_i,q_i)\}_{i=1}^{N},
\tag{1}
\end{equation}
$\tau_i=\{(s_0,a_0),\ldots,(s_{L-1},a_{L-1})\}$ denotes a
state-action trajectory segment of length $L$, $r_i$ is its
cumulative environment reward, and $q_i$ is a physics-inspired
heuristic preference score  that aggregates rule-based measures of
trajectory efficiency, path smoothness, and action smoothness.
The scores $\{q_i\}_{i=1}^{N}$ induce pairwise preference labels over segments, from which a preference reward model is learned, as detailed in the next section. The objective is to generate, at each decision step, a multi-step trajectory that attains high task value, aligns with the rule-derived preferences, and remains within the support of the offline data.
\subsection{Diffusion-Based Trajectory Planning}

Diffuser models the distribution of complete state--action trajectories with a diffusion model and generates multi-step plans
through iterative denoising \cite{Janner2022PlanningWD}.

\subsubsection{Forward process.} Starting from a clean trajectory $\tau_0$, Gaussian noise is progressively injected through a fixed Markov chain, $\tau_t = \sqrt{\alpha_t}\,\tau_{t-1} + \sqrt{1 - \alpha_t}\,\epsilon$ with $\epsilon \sim \mathcal{N}(0, \mathbf{I})$, yielding the noisy trajectory $\tau_t$ at diffusion step $t \in \{1, \ldots, T\}$, where $T$ is the total number of diffusion steps and $\alpha_t \in (0, 1)$ is the per-step noise schedule coefficient.

\subsubsection{Reverse process and clean trajectory estimation.} A noise prediction network $\epsilon_\theta(\tau_t, t)$ is pretrained to approximate the noise injected at each diffusion step. Given the noisy trajectory $\tau_t$, the clean trajectory $\tau_0$ can be estimated in closed form via the standard DDPM \cite{Ho2020DenoisingDP} reparameterization, denoted $\hat{\tau}_0$:
\begin{equation}
\hat{\tau}_0(\tau_t, t) = \frac{1}{\sqrt{\bar{\alpha}_t}}\left(\tau_t - \sqrt{1 - \bar{\alpha}_t}\,\epsilon_\theta(\tau_t, t)\right),
\tag{2}
\end{equation}
where $\bar{\alpha}_t = \prod_{i=1}^{t} \alpha_i$ is the cumulative noise schedule coefficient.

\subsubsection{Reverse sampling.} At inference time, trajectories are sampled with the DDIM \cite{Song2020DenoisingDI} formulation, in which each reverse step decomposes into a predicted mean term $\mu_\theta$ and a stochastic noise term:
\begin{equation}
\begin{aligned}
\tau_{t-1}
&=
\underbrace{
\sqrt{\bar{\alpha}_{t-1}}\,\hat{\tau}_0
+
\sqrt{1-\bar{\alpha}_{t-1}-\sigma_t^2}\,
\epsilon_\theta(\tau_t,t)
}_{\mu_\theta(\tau_t,t)}
+
\sigma_t\epsilon, \\
&\qquad \epsilon \sim \mathcal{N}(0,\mathbf{I}),
\end{aligned}
\tag{3}
\end{equation}
where $\bar{\alpha}_{t-1}$ is the cumulative noise schedule coefficient, $\sigma_t$ is the standard deviation at diffusion step $t$, and $\epsilon$ is standard Gaussian noise.

\subsubsection{Gradient guidance via value network.} To steer sampling toward high-return regions, a value network $V_\phi$ is pretrained on the offline dataset, and its gradient with respect to the clean trajectory estimate $\hat{\tau}_0$ serves as the task guidance signal:
\begin{equation}
g_{\mathrm{task}} = \nabla_{\hat{\tau}_0} V_\phi(\hat{\tau}_0).
\tag{4}
\end{equation}
Injecting this gradient into the reverse update yields the guided sampling rule:
\begin{equation}
\tau_{t-1} = \mu_\theta(\tau_t, t) + \sigma_t \cdot \epsilon + \sigma_t^2 \cdot g_{\mathrm{task}}, \quad \epsilon \sim \mathcal{N}(0, \mathbf{I}),
\tag{5}
\end{equation}
where the $\sigma_t^2$ scaling originates from the modulation effect of the reverse process covariance $\Sigma = \sigma_t^2 \mathbf{I}$ on the mean correction \cite{Janner2022PlanningWD}.

\section{Method}
\begin{figure*}[t]
    \centering
    \includegraphics[width=\textwidth]{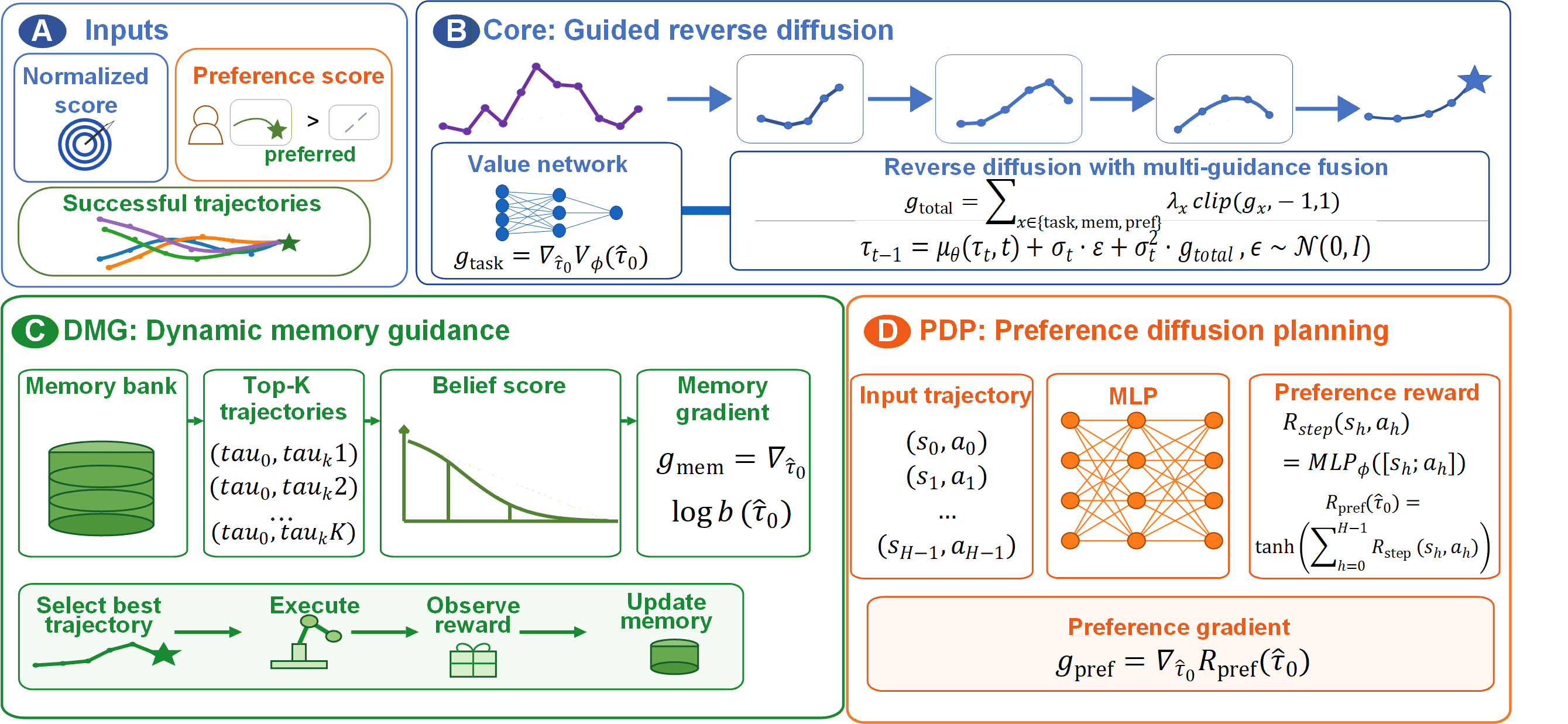}
    \caption{Overall framework of PMD.}
    \label{fig:pmd_framework}
\end{figure*}
\subsection{Framework Overview}

We propose PMD, a diffusion-based offline planner that incorporates trajectory-level preferences at inference time without modifying the pretrained diffusion model. PMD equips a pretrained diffusion planner with two plug-and-play modules: Dynamic Memory Guidance (DMG), which exploits high-quality historical trajectories as a data-supported prior to stabilize generation, and Preference Diffusion Planning (PDP), which learns preference guidance directly from offline comparison data. The overall framework is illustrated in Figure~\ref{fig:pmd_framework}.

\subsection{DMG: Dynamic Memory Guidance}
To mitigate the inherent stochasticity of diffusion sampling and regularize generation toward data-supported behaviors, DMG constructs a memory gradient by retrieving successful trajectories from a memory bank, providing a positive guidance signal at every denoising step. An online update mechanism continually refreshes the memory bank, alleviating the policy degradation that a static memory bank may induce.
 
\subsubsection{Denoised Trajectory Estimation.}
At each decision step, the planner generates a trajectory of $H$ future steps starting from the current environment state $s_0$, represented as a state-action sequence:
\begin{equation}
\tau = \{(s_0, a_0),\, (s_1, a_1),\, \ldots,\, (s_{H-1}, a_{H-1})\},
\tag{6}
\end{equation}
where $s_0$ is the current environment state and $H$ is the planning horizon. Modeling the multi-step trajectory jointly allows the planner to explicitly capture the temporal dependencies between states and actions during generation.

At diffusion step $t$, the clean trajectory estimate $\hat{\tau}_0$ is obtained from the current noisy trajectory $\tau_t$ via Equation~(2). Both the memory gradient and the preference gradient introduced below are computed with respect to this estimate.

\subsubsection{Belief Evaluation and Memory Gradient Computation.}
DMG maintains a memory bank $\mathcal{M}=\{(\tau_i,r_i)\}_{i=1}^{N_M}$ of historical trajectories and their cumulative environment rewards, initialized with $H$-step trajectory--reward segments extracted from the original offline dataset $\mathcal{D}$ defined in the previous section. All states and actions in the memory bank are normalized with the fixed statistics of the offline dataset to keep subsequent distance measurements consistent. During retrieval, the $K$ historical trajectories $\{\tau_k\}_{k=1}^{K}$ most similar to the current candidate trajectory are first selected by raw Euclidean distance, forming the Top-$K$ neighbor set, and the distances are then re-normalized within this set to stabilize the numerical scale:
\begin{equation}
d(\hat{\tau}_0, \tau_k) = \frac{\|\hat{\tau}_0 - \tau_k\|^2}{\mathrm{mean}_j \|\hat{\tau}_0 - \tau_j\|^2 + \epsilon_{\mathrm{num}}},
\tag{7}
\end{equation}
where $\epsilon_{\mathrm{num}}$ is a small constant for numerical stability and the mean is taken over the Top-$K$ neighbor set. The belief value, which measures the conformity of the clean trajectory estimate with historically successful patterns, is defined as:
\begin{equation}
b(\hat{\tau}_0) = \sum_{k=1}^{K} w_k \cdot \exp\!\left(-\lambda_d \cdot d(\hat{\tau}_0, \tau_k)\right),
\tag{8}
\end{equation}
where $\lambda_d=1.0$ is a temperature coefficient. The weight $w_k$ is a softmax over the environment rewards, assigning higher importance to higher-return neighbors:
\begin{equation}
w_k = \frac{\exp(r_k - \max_j r_j)}{\sum_{j=1}^{K} \exp(r_j - \max_j r_j)}.
\tag{9}
\end{equation}
To pull generated trajectories toward high-belief regions, the memory gradient is defined as the gradient of the log-belief with respect to $\hat{\tau}_0$:
\begin{equation}
g_{\mathrm{mem}} = \nabla_{\hat{\tau}_0} \log b(\hat{\tau}_0).
\tag{10}
\end{equation}

This gradient steers candidate trajectories toward reward-weighted, data-supported behaviors.

\subsubsection{Online Memory Update.}
A static memory bank may trap the policy in suboptimal historical patterns; the memory bank is therefore updated online. At the end of each environment episode, the executed trajectory and its cumulative environment reward $r_{\mathrm{out}}$ are inserted into the memory bank, after normalizing the states and actions with the fixed statistics of the offline dataset, denoted $\hat{\tau}_{\mathrm{out}}^{\mathrm{norm}}$:
\begin{equation}
\mathcal{M} \leftarrow \mathcal{M} \cup \{(\hat{\tau}_{\mathrm{out}}^{\mathrm{norm}},\, r_{\mathrm{out}})\}.
\tag{11}
\end{equation}
When the bank size exceeds the capacity $N_{\max}$, the stored trajectories are sorted in ascending order of the cost $c$ and only the top-scoring ones are retained:
\begin{equation}
\begin{aligned}
c &= -S_{\mathrm{norm}},\\
\mathcal{M} &\leftarrow
\mathrm{Top}\text{-}N_{\max}
\big(\mathrm{Sort}_{\mathrm{asc}}(\mathcal{M},c)\big).
\end{aligned}
\tag{12}
\end{equation}

where $S_{\mathrm{norm}}$ is the normalized task score computed from the actual cumulative reward $r_{\mathrm{out}}$. This online iteration keeps the memory gradient aligned with evolving high-quality data during guided sampling, alleviating potential policy degradation associated with a static memory bank.

\subsection{PDP: Preference Diffusion Planning}
PDP learns trajectory-level preferences with a parametric reward model that maps a state--action sequence to a scalar preference reward, measuring the alignment between a trajectory and the rule-derived preferences.
 
\subsubsection{Preference Model Pretraining.} 
The preference reward function is instantiated as a multilayer perceptron (MLP), which maps the state--action pair at each step to a stepwise preference reward:
\begin{equation}
R_{\mathrm{step}}(s_h, a_h) = \mathrm{MLP}_\psi([s_h;\, a_h]),
\tag{13}
\end{equation}
where $[;\,]$ denotes the concatenation operation, and $\mathrm{MLP}_\psi$ consists of two 256 dimensional hidden layers with ReLU activation functions, outputting a scalar. The preference reward for the entire trajectory is obtained by summing the stepwise rewards and applying $\tanh$ normalization:
\begin{equation}
R_{\mathrm{pref}}(\hat{\tau}_0) = \tanh\!\left(\sum_{h=0}^{H-1} R_{\mathrm{step}}(s_h, a_h)\right),
\tag{14}
\end{equation}
where the $\tanh$ function constrains the reward to the range $[-1, 1]$ for numerical stability.
The model is pretrained on pairwise comparisons derived from $\mathcal{D}$: for a trajectory pair $(\tau_i,\tau_j)$, the label is set to $y=1$ if $q_j-q_i>\delta$, $y=0$ if $q_i-q_j>\delta$, and $y=0.5$ otherwise, with $\delta=0.05$. The pairwise BCE term is:
\begin{equation}
\mathcal{L}_{\mathrm{BCE}}
=
-\left[
\begin{aligned}
&y\log\operatorname{sig}
\big(R_{\mathrm{pref}}(\tau_j)-R_{\mathrm{pref}}(\tau_i)\big)
\\
&+(1-y)\log\operatorname{sig}
\big(R_{\mathrm{pref}}(\tau_i)-R_{\mathrm{pref}}(\tau_j)\big)
\end{aligned}
\right],
\tag{15}
\end{equation}
where $\operatorname{sig}(\cdot)$ is the sigmoid function.
For approximately indifferent pairs, a tie regularizer
$\mathcal{L}_{\mathrm{tie}}
=
\mathbb{I}(y=0.5)
\left[
R_{\mathrm{pref}}(\tau_j)
-
R_{\mathrm{pref}}(\tau_i)
\right]^2$
to encourage similar predicted rewards. The final objective is
$\mathcal{L}_{\mathrm{pref}}
=
\mathcal{L}_{\mathrm{BCE}}
+
\beta\mathcal{L}_{\mathrm{tie}}$,
where $\mathbb{I}(\cdot)$ is the indicator function and $\beta$
controls the strength of the tie regularization.

At inference time, the model assigns a scalar proxy preference score
$R_{\mathrm{pref}}(\tau)\in[-1,1]$ to a single trajectory, which
provides the preference gradient in Equation~(16).

\subsubsection{Preference Gradient Computation and Manifold Protection.}
During the diffusion sampling process, the gradient of the preference reward with respect to $\hat{\tau}_0$ is computed based on the clean trajectory estimate $\hat{\tau}_0$, serving as the preference guidance signal:
\begin{equation}
g_{\mathrm{pref}} = \nabla_{\hat{\tau}_0} R_{\mathrm{pref}}(\hat{\tau}_0),
\tag{16}
\end{equation}
whose influence on the generation process is controlled by the scaling factor $\lambda_{\mathrm{pref}}$ in the fusion rule Equation~(17). Together with gradient clipping, this helps limit the deviation of generated trajectories from the pretrained data distribution. For consistent comparison, the Preference Scores of all methods are evaluated using the same pretrained MLP$_\psi$. Since this model also provides preference guidance in PMD, the reported scores primarily reflect alignment with the learned preference reward model.

\subsection{Joint Coupling Guidance and Closed Loop Decision Making}

With the task, memory, and preference guidance signals in hand, the remaining question is how to couple them so that the generated trajectories are both feasible and preference-aligned. We address this with a clipped multi-gradient fusion rule and a closed-loop decision procedure based on a comprehensive evaluation score.

\subsubsection{Clipping and Weighted Fusion of Multiple Gradients.}
The task, memory, and preference gradients are computed independently, element-wise clipped to the range $[-1, 1]$ to prevent gradient explosion, and then fused with their respective scaling factors:

\begin{equation}
\begin{aligned}
g_{\mathrm{total}} = {}& \lambda_{\mathrm{task}} \cdot \mathrm{clip}\!\left(\nabla_{\hat{\tau}_0} V_\phi(\hat{\tau}_0),\, -1,\, 1\right) \\
&+ \lambda_{\mathrm{mem}} \cdot \mathrm{clip}\!\left(\nabla_{\hat{\tau}_0} \log b(\hat{\tau}_0),\, -1,\, 1\right) \\
&+ \lambda_{\mathrm{pref}} \cdot \mathrm{clip}\!\left(\nabla_{\hat{\tau}_0} R_{\mathrm{pref}}(\hat{\tau}_0),\, -1,\, 1\right),
\end{aligned}
\tag{17}
\end{equation}
where $V_\phi$ is the pretrained value network, and $\lambda_{\mathrm{task}}$, $\lambda_{\mathrm{mem}}$, and $\lambda_{\mathrm{pref}}$ are the scaling factors for task, memory, and preference, respectively.

\subsubsection{Guided Sampling Formula.}
Injecting the fused gradient into the reverse denoising update yields the guided sampling rule:
\begin{equation}
\tau_{t-1} = \mu_\theta(\tau_t, t) + \sigma_t \cdot \epsilon + \sigma_t^2 \cdot g_{\mathrm{total}}, \quad \epsilon \sim \mathcal{N}(0, \mathbf{I}),
\tag{18}
\end{equation}
where $\mu_\theta(\tau_t, t)$ is the reverse denoising mean predicted by the pretrained diffusion model, $\sigma_t$ is the standard deviation at the current diffusion step, and $\epsilon$ is standard Gaussian noise.

\subsubsection{Comprehensive Evaluation and Trajectory Selection.}
Each candidate trajectory is assigned a comprehensive evaluation score that balances the task value against the preference reward:
\begin{equation}
S(\hat{\tau}_0^{(i)}) = V_\phi(\hat{\tau}_0^{(i)}) + \gamma \cdot R_{\mathrm{pref}}(\hat{\tau}_0^{(i)}),
\tag{19}
\end{equation}
where $\gamma$ controls the weight of the preference score in trajectory selection, while $\lambda_{\mathrm{pref}}$ in Equation~(17) controls the strength of the preference gradient during sampling, the two operate at different stages of sampling and selection, respectively. The algorithm directly selects the trajectory with the highest comprehensive score from the full candidate set as the selected trajectory at the current decision step:
 
\begin{equation}
\tau_{\mathrm{sel}}
=
\arg\max_{\hat{\tau}_0^{(i)}}
S(\hat{\tau}_0^{(i)}).
\tag{20}
\end{equation}
The first action $a_0$ of the selected trajectory is executed in the environment, after which the planner observes the new state and repeats the planning procedure. At the end of the episode, the complete executed trajectory and its cumulative environment reward are used to update the memory bank.
\section{Experiments}

\subsection{Experimental Setup}
We evaluate PMD on HalfCheetah-medium-expert-v2, Walker2d-medium-expert-v2, and the Maze2D tasks from D4RL \cite{Fu2020D4RLDF}. All methods are evaluated over 50 episodes using fixed random seeds. All experiments were conducted on a server equipped with an
NVIDIA RTX 3090 GPU (24 GB) and an Intel Xeon Gold 6330 CPU,
using Python 3.8.10, PyTorch 1.11.0, and CUDA 11.3. For each environment, the diffusion planner, value network, and preference model are pretrained separately. Trajectory segments are extracted using a sliding window of length 8 and stride 4, with 10,000 trajectory pairs sampled per environment. Physics inspired heuristic scores
are then used to construct pairwise preference labels. The heuristic
score is defined as $q(\tau)=2q_{\mathrm{eff}}(\tau)+q_{\mathrm{path}}(\tau) +0.5q_{\mathrm{act}}(\tau)$, where the three terms measure trajectory efficiency, path smoothness, and action smoothness,
respectively. The same preference definition and weights are used across all five environments without individual weight tuning. For a pair $(\tau_i,\tau_j)$, the label is set to $y=1$ if $q(\tau_j)-q(\tau_i)>0.05$, $y=0$ if $q(\tau_i)-q(\tau_j)>0.05$, and $y=0.5$ otherwise. The preference model is trained for 100 epochs using
AdamW with a learning rate of $10^{-3}$, a batch size
of 32, and a weight decay of $10^{-5}$.

We report the Normalized Score \cite{Fu2020D4RLDF} for task performance and the Preference Score produced by the pretrained preference model for alignment with the rule derived preferences.
The Preference Score is multiplied by 100 only for experimental
reporting. PMD is compared with Diffuser, Trajectory Transformer (TT) \cite{Janner2021OfflineRL}, Decision Diffuser (DD) \cite{Ajay2022IsCG}, and MLP-based Markovian Reward (MR) \cite{Christiano2017DeepRL,Lee2021PEBBLEFI}. TT and DD are adapted for preference alignment through posterior reranking. For the trade off analysis, the two metrics are normalized by the best result in each environment and combined using weight $\lambda$, where $\lambda=0$ considers only preference alignment and $\lambda=1$ considers only task performance. The main training and inference settings are summarized in Table~\ref{tab:implementation}.
\begin{table}[t]
\centering
\small
\setlength{\tabcolsep}{3pt}
\begin{tabular}{@{}lc@{}}
\hline
Configuration & Value \\
\hline
Planning horizon $H$ & 32 \\
Diffusion steps $T$ & 20 \\
Candidate number $N_c$ & 64 \\
Top-$K$ retrieval & 10 \\
Memory capacity $N_{\max}$ & 50 \\
Guidance weights
$(\lambda_{\mathrm{task}}/\lambda_{\mathrm{mem}}/
\lambda_{\mathrm{pref}})$
& $0.5/0.05/0.01$ \\
Selection weight $\gamma$ & 0.1 \\
\hline
\end{tabular}
\caption{Main implementation settings.}
\label{tab:implementation}
\end{table}

\subsection{Overall Performance}

\begin{table}[!t]
\centering
\setlength{\tabcolsep}{1pt}
\begin{tabular}{lccccc c}
\hline
Algorithm & HalfCheetah & Walker2d & \multicolumn{3}{c}{Maze2D} & Avg. \\
\cline{4-6}
 & & & umaze & medium & large & \\
\hline
\multicolumn{7}{l}{\textit{Norm. Score}} \\
\hline
Diffuser & 44.0 & \textbf{107.7} & \textbf{183.6} & 50.9 & 38.0 & 84.8 \\
PMD      & 79.1 & 106.9 & 176.4 & \textbf{52.1} & \textbf{42.7} & \textbf{91.4} \\
MR       & 46.1 & 48.7 & 166.0 & 43.0 & 31.8 & 67.1 \\
DD       & 42.0 & 66.3 & 1.4 & 17.4 & 3.6 & 26.1 \\
TT       & \textbf{89.5} & 87.2 & 42.7 & 41.4 & 27.7 & 57.7 \\
\hline
\multicolumn{7}{l}{\textit{Pref. Score}} \\
\hline
Diffuser & 1.1 & 7.1 & 1.6 & 1.7 & \textbf{1.7} & 2.6 \\
PMD      & \textbf{1.3} & 8.2 & \textbf{1.7} & \textbf{2.0} & \textbf{1.7} & \textbf{3.0} \\
MR       & 0.8 & 6.4 & 1.5 & 1.9 & 1.3 & 2.4 \\
DD       & 0.1 & 1.0 & 1.3 & 1.9 & 1.0 & 1.1 \\
TT       & 0.9 & \textbf{8.3} & 1.6 & 1.0 & 1.4 & 2.6 \\
\hline
\end{tabular}
\caption{Comparison of Normalized Score and Preference Score.}
\label{tab:main_results}
\end{table}

Table~\ref{tab:main_results} reports the Normalized Score and Preference Score of PMD and all baselines across the five environments. 
\begin{figure}[!htbp]
    \centering
    \includegraphics[width=\columnwidth]{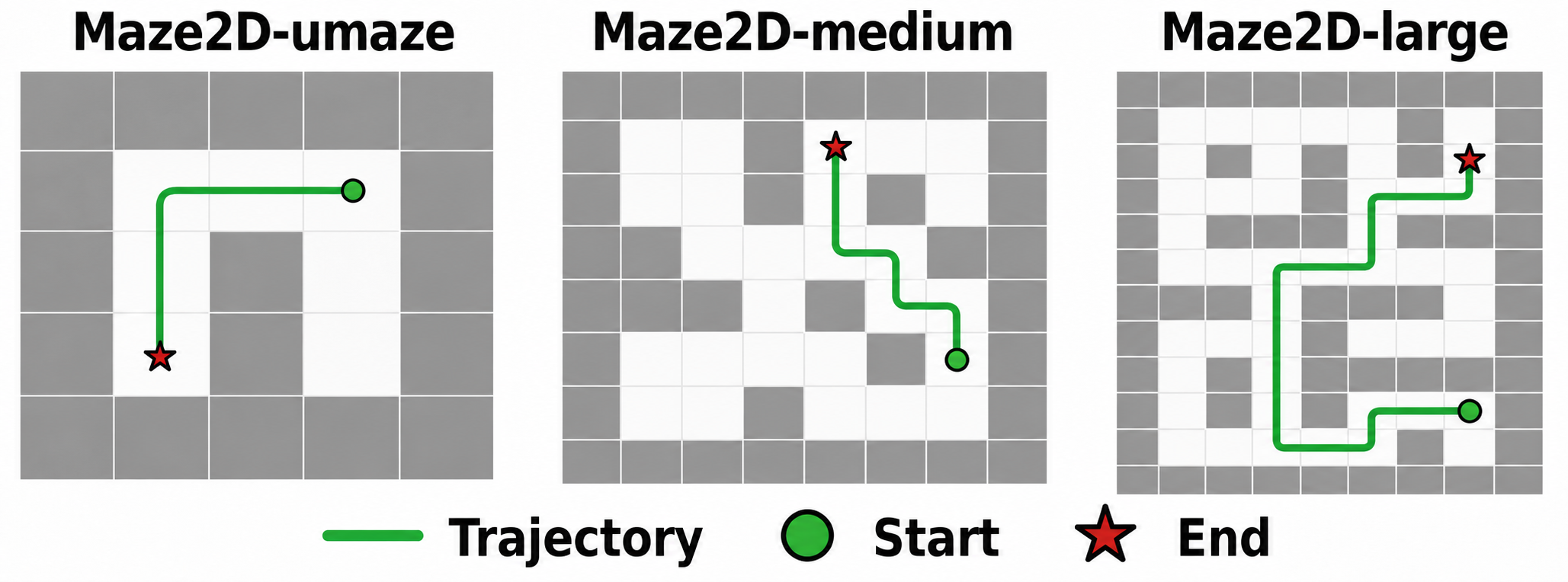}
    \caption{Layouts of the Three Maze2D Environments.}
    \label{fig:trajectories}
\end{figure}
\begin{table*}[t]
\centering
\setlength{\tabcolsep}{10pt}
\begin{tabular}{lcccccc}
\hline
Environment & \multicolumn{2}{c}{w/o Preference} & \multicolumn{2}{c}{w/o Memory} & \multicolumn{2}{c}{Full PMD} \\
\cline{2-3} \cline{4-5} \cline{6-7}
 & Norm. Score & Pref. Score & Norm. Score & Pref. Score & Norm. Score & Pref. Score \\
\hline
HalfCheetah   & 44.0  & 1.0 & 43.4  & 1.2 & \textbf{79.1}  & \textbf{1.3} \\
Walker2d      & 106.7 & 8.0 & 86.0  & 8.1 & \textbf{106.9} & \textbf{8.2} \\
Maze2D-umaze  & 172.7 & 1.5 & 168.9 & 1.5 & \textbf{176.4} & \textbf{1.7} \\
Maze2D-medium & 46.5  & 1.7 & 50.5  & 1.9 & \textbf{52.1}  & \textbf{2.0} \\
Maze2D-large  & 40.6  & 1.5 & 34.3  & \textbf{1.7} & \textbf{42.7} & \textbf{1.7} \\
\hline
\end{tabular}
\caption{Ablation study on memory and preference modules.}
\label{tab:ablation}
\end{table*}
PMD achieves the highest average Normalized Score of 91.4, compared with 84.8 for Diffuser, and obtains the best results on Maze2D-medium and Maze2D-large. Diffuser achieves the highest score on Maze2D-umaze and slightly exceeds PMD on Walker2d. TT obtains the highest Normalized Score of 89.5 on HalfCheetah, but records lower scores on Walker2d and Maze2D, which involve balance control and long-horizon planning. DD obtains low scores on Maze2D, while MR records relatively low scores across the evaluated environments.

\begin{figure}[!htbp]
    \centering
    \includegraphics[width=\columnwidth]{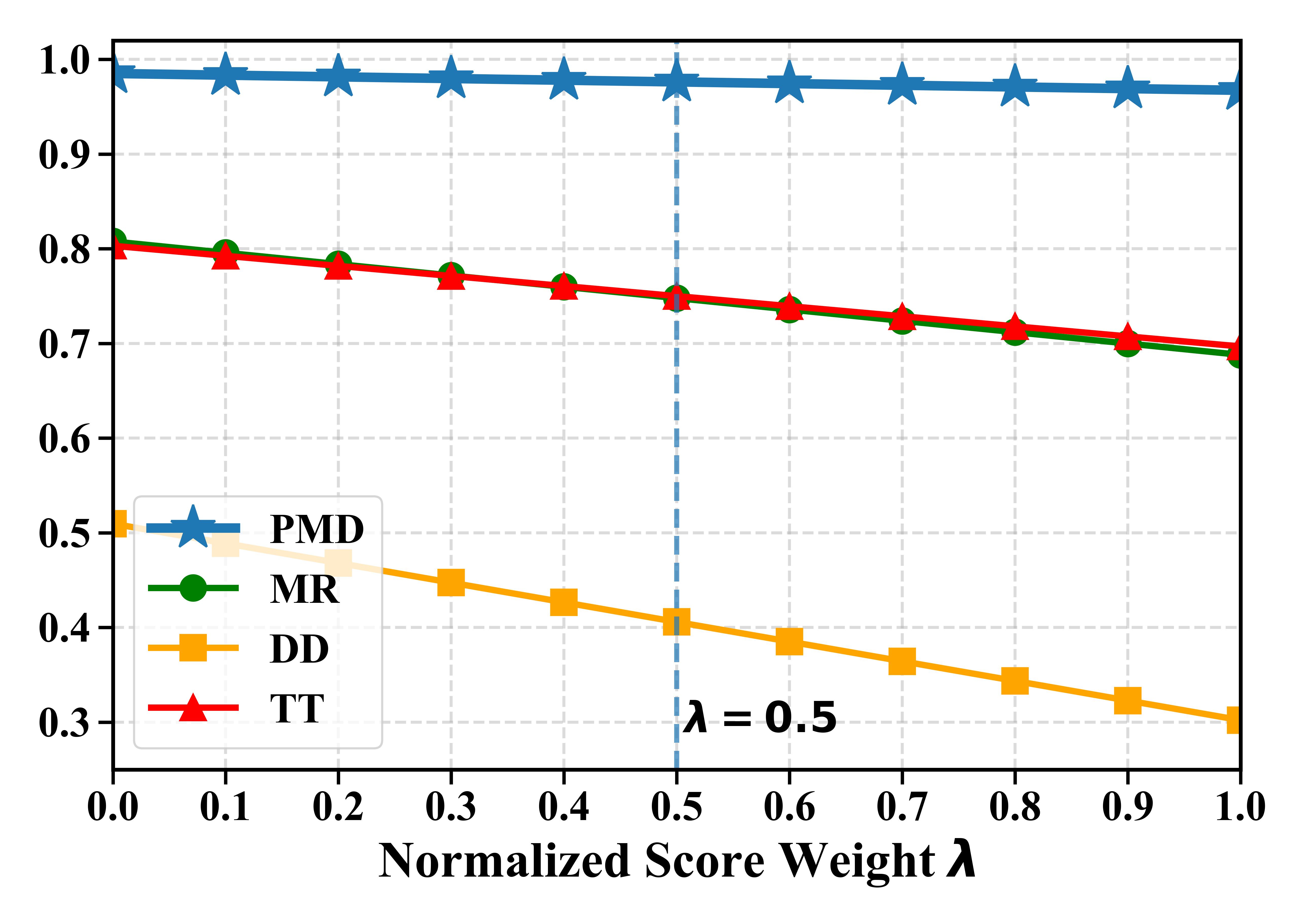}
    \caption{Performance under Different Metric Weights}
    \label{fig:Normalized Score}
\end{figure}

PMD achieves the highest average Preference Score. PMD outperforms Diffuser in four environments and achieves the same score on Maze2D-large at the reported precision. TT obtains a slightly higher Preference Score of 8.3 on Walker2d, compared with 8.2 for PMD, but its Normalized Score is 87.2, which is lower than the 106.9 achieved by PMD. PMD better balances preference alignment and task performance. MR achieves results comparable to PMD on Maze2D but obtains lower Preference Scores on the locomotion tasks, while DD records the lowest Preference Score in most environments.

Figure~\ref{fig:Normalized Score} presents the sensitivity analysis
under different values of $\lambda$. PMD consistently achieves the highest weighted evaluation score and remains stable across the entire range of $\lambda$, demonstrating a robust balance between task performance and preference alignment. In contrast, DD declines rapidly as $\lambda$ increases, while MR and TT exhibit similar downward trends and remain below PMD throughout.

\subsection{Ablation Study}
\begin{figure}[!htbp]
    \centering
    \includegraphics[width=\columnwidth]{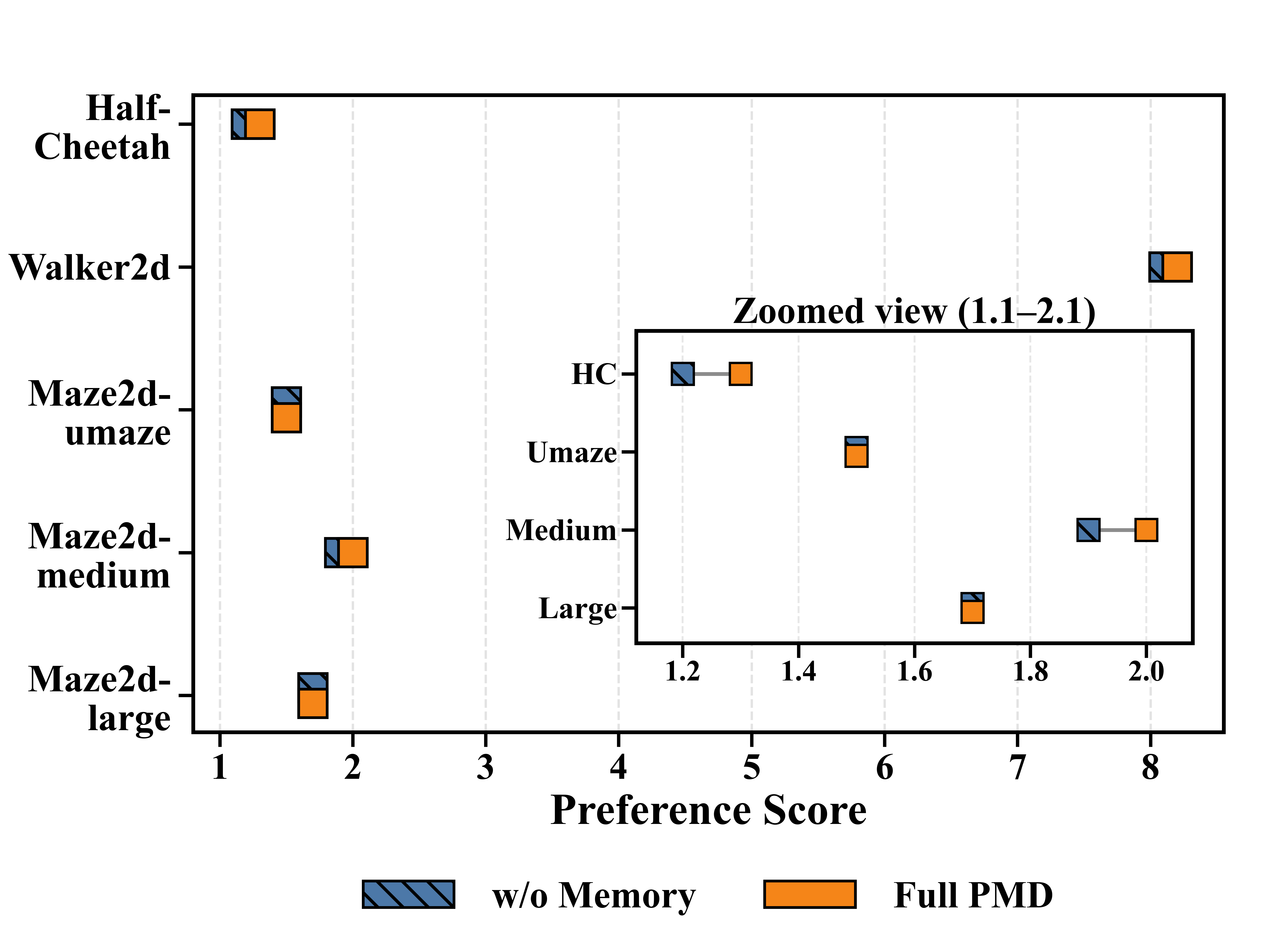}
    \caption{Preference Score Comparison of Full PMD and w/o Memory.}
    \label{fig:pref}
\end{figure}

To isolate the effect of the memory module on preference alignment, Figure~\ref{fig:pref} compares the Preference Scores of Full PMD and w/o Memory. In all environments, Full PMD achieves a Preference Score no lower than w/o Memory, indicating complementary benefits of DMG and PDP under the evaluated preference objective. However, evaluated preferences may be compatible with high return historical behaviors; effectiveness of the two guidance mechanisms under conflicting preference objectives remains unverified.
\begin{table}[t]
    \centering
    \small
    \setlength{\tabcolsep}{4pt}
    \begin{tabular}{lccc}
        \toprule
        \multicolumn{4}{c}{\textit{Offline-to-Generated Coverage Distance}} \\
        \midrule
        Environment & w/o Preference & w/o Memory & Full PMD \\
        \midrule
        HalfCheetah   & 2.353 & 2.365 & \textbf{2.290} \\
        Walker2d      & 2.145 & 2.147 & \textbf{2.063} \\
        Maze2D-umaze  & 1.086 & 1.072 & \textbf{0.855} \\
        Maze2D-medium & 0.886 & 0.887 & \textbf{0.852} \\
        Maze2D-large  & 0.899 & 0.836 & \textbf{0.792} \\
        \midrule
        \multicolumn{4}{c}{\textit{Generated-to-Offline Distance and OOD Rate}} \\
        \midrule
        \multicolumn{2}{l}{Method} & G2O Dist. & OOD (\%) \\
        \midrule
        \multicolumn{2}{l}{Diffuser} & 0.398 & 7.3 \\
        \multicolumn{2}{l}{Diffuser + DMG} & \textbf{0.367} & \textbf{6.0} \\
        \bottomrule
    \end{tabular}
    \caption{Distributional analysis of offline data coverage and generated sample proximity.}
    \label{tab:coverage_distance}
\end{table}

Table~\ref{tab:ablation} reports the ablation results for PDP and DMG. Full PMD achieves the highest Normalized Score in all five environments, demonstrating complementary contributions of both modules. On HalfCheetah, removing PDP or DMG reduces the Normalized Score from 79.1 to 44.0 or 43.4, respectively. On Walker2d, removing DMG causes a larger performance reduction, highlighting its role in maintaining task performance. Removing PDP reduces the average Preference Score from 3.0 to 2.7, indicating its effectiveness in improving alignment with the learned preference reward model. These results suggest that the contributions of PDP and DMG vary across environments and that both modules benefit trajectory planning under the evaluated preference objective.

Coverage Distance measures the average distance from each offline reference point to its nearest generated point in the normalized state and action space. All variants use identical normalization statistics, reference sets, and numbers of generated points. Table~\ref{tab:coverage_distance} shows that Full PMD achieves the lowest Coverage Distance in all five environments, indicating improved coverage of offline reference samples.
To further assess the regularizing effect of DMG, G2O Distance measures the mean Euclidean distance from generated points to their nearest offline reference points in the state and action space normalized using offline data statistics. We sample 200,000 offline reference points and 10,000 generated points per trial over 10 trials. Out-of-distribution (OOD) rate is the fraction of generated points with nearest-neighbor distance above the 90th percentile of offline nearest-neighbor distances. Without preference guidance, averaged over five environments, DMG reduces G2O Distance from 0.398 to 0.367 and OOD rate from 7.3\% to 6.0\%.

\section{Conclusion}

We presented Plan Memory Diffuser (PMD), an inference-time framework that aligns diffusion-based offline planning with trajectory-level preferences without retraining the pretrained planner. PMD couples Dynamic Memory Guidance, which constructs a memory gradient from an online-updated bank of high-quality historical trajectories to regularize trajectory generation toward regions supported by offline data, with Preference Diffusion Planning, which steers sampling through gradients of a preference reward model learned from rule-derived pairwise comparisons. A clipped weighted fusion of the task, memory, and preference gradients, together with a comprehensive selection score, provides a stable balance between trajectory feasibility and preference alignment. 
Experiments on HalfCheetah, Walker2d, and Maze2D demonstrate that PMD achieves the highest average Normalized Score and Preference Score among the compared methods while providing more complete coverage of the offline reference samples. Additional distributional analysis indicates that DMG reduces the deviation of generated samples from offline data, supporting its role as a soft distributional regularizer. 
The current study is limited to a fixed heuristic preference objective, and adaptation to new preferences requires training a corresponding preference reward model. Future work will explore diverse and conflicting preferences, independent preference evaluation, and broader control scenarios.

\section*{Acknowledgments}
This work was supported by the National Natural Science Foundation of China (No.62672413, No.62541327, No. 62302396).
\bibliography{aaai2027}

@article{Christiano2017DeepRL,
  title={Deep Reinforcement Learning from Human Preferences},
  author={Paul Francis Christiano and Jan Leike and Tom B. Brown and Miljan Martic and Shane Legg and Dario Amodei},
  journal={ArXiv},
  year={2017},
  volume={abs/1706.03741},
  url={https://api.semanticscholar.org/CorpusID:4787508}
}

@inproceedings{Kang2023BeyondRO,
  title={Beyond Reward: Offline Preference-guided Policy Optimization},
  author={Kang, Yachen and Shi, Diyuan and Liu, Jinxin and He, Li and Wang, Donglin},
  booktitle={International Conference on Machine Learning},
  year={2023},
  url={https://api.semanticscholar.org/CorpusID:258887408}
}

@inproceedings{Janner2022PlanningWD,
  title={Planning with Diffusion for Flexible Behavior Synthesis},
  author={Michael Janner and Yilun Du and Joshua B. Tenenbaum and Sergey Levine},
  booktitle={International Conference on Machine Learning},
  year={2022},
  url={https://api.semanticscholar.org/CorpusID:248965046}
}

@article{Ajay2022IsCG,
  title={Is Conditional Generative Modeling all you need for Decision-Making?},
  author={Anurag Ajay and Yilun Du and Abhi Gupta and Joshua B. Tenenbaum and T. Jaakkola and Pulkit Agrawal},
  journal={ArXiv},
  year={2022},
  volume={abs/2211.15657},
  url={https://api.semanticscholar.org/CorpusID:254044710}
}

@article{Wang2022DiffusionPA,
  title={Diffusion Policies as an Expressive Policy Class for Offline Reinforcement Learning},
  author={Zhendong Wang and Jonathan J. Hunt and Mingyuan Zhou},
  journal={ArXiv},
  year={2022},
  volume={abs/2208.06193},
  url={https://api.semanticscholar.org/CorpusID:251554821}
}

@article{Kim2023PreferenceTM,
  title={Preference Transformer: Modeling Human Preferences using Transformers for RL},
  author={Changyeon Kim and Jongjin Park and Jinwoo Shin and Honglak Lee and P. Abbeel and Kimin Lee},
  journal={ArXiv},
  year={2023},
  volume={abs/2303.00957},
  url={https://api.semanticscholar.org/CorpusID:257279836}
}

@inproceedings{Zhang2024FlowTB,
  title={Flow to Better: Offline Preference-based Reinforcement Learning via Preferred Trajectory Generation},
  author={Zhilong Zhang and Yihao Sun and Junyin Ye and Tian-Shuo Liu and Jiaji Zhang and Yang Yu},
  booktitle={International Conference on Learning Representations},
  year={2024},
  url={https://api.semanticscholar.org/CorpusID:271746228}
}

@inproceedings{Li2023HierarchicalDF,
  title={Hierarchical Diffusion for Offline Decision Making},
  author={Wenhao Li and Xiangfeng Wang and Bo Jin and Hongyuan Zha},
  booktitle={International Conference on Machine Learning},
  year={2023},
  url={https://api.semanticscholar.org/CorpusID:260859191}
}

@inproceedings{Liang2023AdaptDiffuserDM,
  title={AdaptDiffuser: Diffusion Models as Adaptive Self-evolving Planners},
  author={Zhixuan Liang and Yao Mu and Mingyu Ding and Fei Ni and Masayoshi Tomizuka and Ping Luo},
  booktitle={International Conference on Machine Learning},
  year={2023},
  url={https://api.semanticscholar.org/CorpusID:256598386}
}

@inproceedings{Lee2021PEBBLEFI,
  title={PEBBLE: Feedback-Efficient Interactive Reinforcement Learning via Relabeling Experience and Unsupervised Pre-training},
  author={Kimin Lee and Laura M. Smith and P. Abbeel},
  booktitle={International Conference on Machine Learning},
  year={2021},
  url={https://api.semanticscholar.org/CorpusID:235377145}
}

@article{He2023ManifoldPG,
  title={Manifold Preserving Guided Diffusion},
  author={Yutong He and Naoki Murata and Chieh-Hsin Lai and Yuhta Takida and Toshimitsu Uesaka and Dongjun Kim and Wei-Hsiang Liao and Yuki Mitsufuji and J. Zico Kolter and Ruslan Salakhutdinov and Stefano Ermon},
  journal={ArXiv},
  year={2023},
  volume={abs/2311.16424},
  url={https://api.semanticscholar.org/CorpusID:265466093}
}

@inproceedings{Goyal2022RetrievalAugmentedRL,
  title={Retrieval-Augmented Reinforcement Learning},
  author={Anirudh Goyal and Abram L. Friesen and Andrea Banino and Th{\'e}ophane Weber and Nan Rosemary Ke and Adri{\`a} Puigdom{\`e}nech Badia and Arthur Guez and Mehdi Mirza and Ksenia Konyushkova and Michal Valko and Simon Osindero and Timothy P. Lillicrap and Nicolas Manfred Otto Heess and Charles Blundell},
  booktitle={International Conference on Machine Learning},
  year={2022},
  url={https://api.semanticscholar.org/CorpusID:246904594}
}

@inproceedings{Sadigh2017ActivePL,
  title={Active Preference-Based Learning of Reward Functions},
  author={Dorsa Sadigh and Anca D. Dragan and S. Shankar Sastry and Sanjit A. Seshia},
  booktitle={Robotics: Science and Systems Conference},
  year={2017},
  url={https://api.semanticscholar.org/CorpusID:12226563}
}

@inproceedings{Gao2022ScalingLF,
  title={Scaling Laws for Reward Model Overoptimization},
  author={Leo Gao and John Schulman and Jacob Hilton},
  booktitle={International Conference on Machine Learning},
  year={2023},
  url={https://api.semanticscholar.org/CorpusID:252992904}
}

@inproceedings{Fujimoto2018OffPolicyDR,
  title={Off-Policy Deep Reinforcement Learning without Exploration},
  author={Scott Fujimoto and David Meger and Doina Precup},
  booktitle={International Conference on Machine Learning},
  year={2019},
  url={https://api.semanticscholar.org/CorpusID:54457299}
}

@inproceedings{Suh2023FightingUW,
  title={Fighting Uncertainty with Gradients: Offline Reinforcement Learning via Diffusion Score Matching},
  author={H. J. Terry Suh and Glen Chou and Hongkai Dai and Lujie Yang and Abhishek Gupta and Russ Tedrake},
  booktitle={Conference on Robot Learning},
  year={2023},
  url={https://api.semanticscholar.org/CorpusID:259252513}
}

@article{Dong2023AlignDiffAD,
  title={AlignDiff: Aligning Diverse Human Preferences via Behavior-Customisable Diffusion Model},
  author={Zibin Dong and Yifu Yuan and Jianye Hao and Fei Ni and Yao Mu and Yan Zheng and Yujing Hu and Tangjie Lv and Changjie Fan and Zhipeng Hu},
  journal={ArXiv},
  year={2023},
  volume={abs/2310.02054},
  url={https://api.semanticscholar.org/CorpusID:263609296}
}

@inproceedings{Janner2021OfflineRL,
  title={Offline Reinforcement Learning as One Big Sequence Modeling Problem},
  author={Michael Janner and Qiyang Li and Sergey Levine},
  booktitle={Neural Information Processing Systems},
  year={2021},
  url={https://api.semanticscholar.org/CorpusID:235313679}
}

@article{Ho2020DenoisingDP,
  title={Denoising Diffusion Probabilistic Models},
  author={Jonathan Ho and Ajay Jain and P. Abbeel},
  journal={ArXiv},
  year={2020},
  volume={abs/2006.11239},
  url={https://api.semanticscholar.org/CorpusID:219955663}
}

@article{Song2020DenoisingDI,
  title={Denoising Diffusion Implicit Models},
  author={Jiaming Song and Chenlin Meng and Stefano Ermon},
  journal={ArXiv},
  year={2020},
  volume={abs/2010.02502},
  url={https://api.semanticscholar.org/CorpusID:222140788}
}

@article{Ibarz2018RewardLF,
  title={Reward learning from human preferences and demonstrations in Atari},
  author={Borja Ibarz and Jan Leike and Tobias Pohlen and Geoffrey Irving and Shane Legg and Dario Amodei},
  journal={ArXiv},
  year={2018},
  volume={abs/1811.06521},
  url={https://api.semanticscholar.org/CorpusID:53424488}
}

@article{Lee2021BPrefBP,
  title={B-Pref: Benchmarking Preference-Based Reinforcement Learning},
  author={Kimin Lee and Laura M. Smith and Anca D. Dragan and P. Abbeel},
  journal={ArXiv},
  year={2021},
  volume={abs/2111.03026},
  url={https://api.semanticscholar.org/CorpusID:237250049}
}

@article{Palan2019LearningRF,
  title={Learning Reward Functions by Integrating Human Demonstrations and Preferences},
  author={Malayandi Palan and Nicholas C. Landolfi and Gleb Shevchuk and Dorsa Sadigh},
  journal={ArXiv},
  year={2019},
  volume={abs/1906.08928},
  url={https://api.semanticscholar.org/CorpusID:195317079}
}

@article{Shin2023BenchmarksAA,
  title={Benchmarks and Algorithms for Offline Preference-Based Reward Learning},
  author={Daniel Sung Hyun Shin and Anca D. Dragan and Daniel S. Brown},
  journal={ArXiv},
  year={2023},
  volume={abs/2301.01392},
  url={https://api.semanticscholar.org/CorpusID:255416247}
}

@article{Hejna2023InversePL,
  title={Inverse Preference Learning: Preference-based RL without a Reward Function},
  author={Joey Hejna and Dorsa Sadigh},
  journal={ArXiv},
  year={2023},
  volume={abs/2305.15363},
  url={https://api.semanticscholar.org/CorpusID:258865730}
}

@article{Levine2020OfflineRL,
  title={Offline Reinforcement Learning: Tutorial, Review, and Perspectives on Open Problems},
  author={Sergey Levine and Aviral Kumar and G. Tucker and Justin Fu},
  journal={ArXiv},
  year={2020},
  volume={abs/2005.01643},
  url={https://api.semanticscholar.org/CorpusID:218486979}
}

@article{Kumar2020ConservativeQF,
  title={Conservative Q-Learning for Offline Reinforcement Learning},
  author={Aviral Kumar and Aurick Zhou and G. Tucker and Sergey Levine},
  journal={ArXiv},
  year={2020},
  volume={abs/2006.04779},
  url={https://api.semanticscholar.org/CorpusID:219530894}
}

@misc{
xiao2024safediffuser,
title={SafeDiffuser: Safe Planning with Diffusion Probabilistic Models},
author={Wei Xiao and Tsun-Hsuan Wang and Chuang Gan and Ramin Hasani and Mathias Lechner and Daniela Rus},
year={2024},
url={https://openreview.net/forum?id=Q8ypeYHKFO}
}

@article{Yu2020GradientSF,
  title={Gradient Surgery for Multi-Task Learning},
  author={Tianhe Yu and Saurabh Kumar and Abhishek Gupta and Sergey Levine and Karol Hausman and Chelsea Finn},
  journal={ArXiv},
  year={2020},
  volume={abs/2001.06782},
  url={https://api.semanticscholar.org/CorpusID:210839011}
}

@inproceedings{NEURIPS2021_9d27fdf2,
 author = {Liu, Bo and Liu, Xingchao and Jin, Xiaojie and Stone, Peter and Liu, Qiang},
 booktitle = {Advances in Neural Information Processing Systems},
 editor = {M. Ranzato and A. Beygelzimer and Y. Dauphin and P.S. Liang and J. Wortman Vaughan},
 pages = {18878--18890},
 publisher = {Curran Associates, Inc.},
 title = {Conflict-Averse Gradient Descent for Multi-task learning},
 url = {https://proceedings.neurips.cc/paper_files/paper/2021/file/9d27fdf2477ffbff837d73ef7ae23db9-Paper.pdf},
 volume = {34},
 year = {2021}
}

@article{Park2022SURFSR,
  title={SURF: Semi-supervised Reward Learning with Data Augmentation for Feedback-efficient Preference-based Reinforcement Learning},
  author={Jongjin Park and Younggyo Seo and Jinwoo Shin and Honglak Lee and P. Abbeel and Kimin Lee},
  journal={ArXiv},
  year={2022},
  volume={abs/2203.10050},
  url={https://api.semanticscholar.org/CorpusID:247613305}
}

@InProceedings{pmlr-v235-li24bf,
  title = 	 {{D}iff{S}titch: Boosting Offline Reinforcement Learning with Diffusion-based Trajectory Stitching},
  author =       {Li, Guanghe and Shan, Yixiang and Zhu, Zhengbang and Long, Ting and Zhang, Weinan},
  booktitle = 	 {Proceedings of the 41st International Conference on Machine Learning},
  pages = 	 {28597--28609},
  year = 	 {2024},
  editor = 	 {Salakhutdinov, Ruslan and Kolter, Zico and Heller, Katherine and Weller, Adrian and Oliver, Nuria and Scarlett, Jonathan and Berkenkamp, Felix},
  volume = 	 {235},
  series = 	 {Proceedings of Machine Learning Research},
  month = 	 {21--27 Jul},
  publisher =    {PMLR},
  url = 	 {https://proceedings.mlr.press/v235/li24bf.html}
}

@inproceedings{NEURIPS2024_67ea314d,
 author = {Lee, Jaewoo and Yun, Sujin and Yun, Taeyoung and Park, Jinkyoo},
 booktitle = {Advances in Neural Information Processing Systems},
 doi = {10.52202/079017-1808},
 editor = {A. Globerson and L. Mackey and D. Belgrave and A. Fan and U. Paquet and J. Tomczak and C. Zhang},
 pages = {56766--56801},
 publisher = {Curran Associates, Inc.},
 title = {GTA: Generative Trajectory Augmentation with Guidance for Offline Reinforcement Learning},
 url = {https://proceedings.neurips.cc/paper_files/paper/2024/file/67ea314d1df751bbf99ab664ae3049a5-Paper-Conference.pdf},
 volume = {37},
 year = {2024}
}

@inproceedings{Bansal2023UniversalGuidance,
  title={Universal Guidance for Diffusion Models},
  author={Bansal, Arpit and Chu, Hong-Min and Schwarzschild, Avi
          and Sengupta, Soumyadip and Goldblum, Micah
          and Geiping, Jonas and Goldstein, Tom},
  booktitle={Proceedings of the IEEE/CVF Conference on Computer Vision
             and Pattern Recognition Workshops},
  year={2023}
}

@article{Fu2020D4RLDF,
  title={D4RL: Datasets for Deep Data-Driven Reinforcement Learning},
  author={Justin Fu and Aviral Kumar and Ofir Nachum and G. Tucker and Sergey Levine},
  journal={ArXiv},
  year={2020},
  volume={abs/2004.07219},
  url={https://api.semanticscholar.org/CorpusID:215827910}
}

@inproceedings{venkatraman2024reasoning,
  title={Reasoning with latent diffusion in offline reinforcement learning},
  author={Venkatraman, Siddarth and Khaitan, Shivesh and Akella, Ravi Tej and Dolan, John and Schneider, Jeff and Berseth, Glen},
  booktitle={International Conference on Learning Representations},
  volume={2024},
  pages={48252--48273},
  year={2024}
}

\clearpage

\appendix

\section{Appendix A: Evaluation Metrics}
\label{app:evaluation_metrics}

\subsection{Normalized Score}

Normalized Score measures task performance following the D4RL
evaluation protocol. For an episode with cumulative reward
\(R_{\mathrm{raw}}\), it is calculated as
\begin{equation}
S_{\mathrm{norm}}
=
100\times
\frac{R_{\mathrm{raw}}-R_{\mathrm{ref,min}}}
{R_{\mathrm{ref,max}}-R_{\mathrm{ref,min}}},
\end{equation}
where \(R_{\mathrm{ref,min}}\) and \(R_{\mathrm{ref,max}}\) are the
reference returns provided by D4RL. The reported result is averaged
over 50 evaluation episodes.

\subsection{Preference Score}

Preference Score measures trajectory alignment with the rule-derived
preferences. All methods are evaluated using the same pretrained
preference model \(R_{\mathrm{pref}}\). The reported score is
\begin{equation}
S_{\mathrm{pref}}
=
100\times\frac{1}{50}
\sum_{i=1}^{50}
R_{\mathrm{pref}}\left(\tau^{(i)}\right),
\end{equation}
where \(\tau^{(i)}\) denotes the evaluated trajectory in the \(i\)-th
episode. The factor of 100 is used only for result presentation and
does not affect model training or diffusion guidance.

\subsection{Coverage Distance}

Coverage Distance measures the coverage of the offline state--action
support in the normalized state--action space. Let
\(\mathcal{D}_{\mathrm{ref}}=\{z_j\}_{j=1}^{N_{\mathrm{ref}}}\)
be the offline reference set and
\(\mathcal{D}_{\mathrm{gen}}=\{\widehat{z}_k\}_{k=1}^{N_{\mathrm{gen}}}\)
be the generated set, where each point is a normalized state--action
pair. The metric is defined as
\begin{equation}
D_{\mathrm{cov}}
=
\frac{1}{N_{\mathrm{ref}}}
\sum_{j=1}^{N_{\mathrm{ref}}}
\min_{k}
\left\|z_j-\widehat{z}_k\right\|_2.
\end{equation}
A lower value indicates more complete coverage. All variants use the
same reference set, normalization statistics, and number of generated
trajectory points.

A lower value indicates more complete coverage of the offline data
support. All variants use the same reference set, normalization
statistics, and number of generated trajectory points.

\section{Appendix B: Preference Model Training Details}
\label{app:preference_training}

A separate preference model is trained for each environment.
During data preprocessing, fixed-length trajectory segments
are extracted from the corresponding offline dataset using a
sliding window. The preference-segment length is
$H_{\mathrm{pref}}=8$, and the window stride is 4. This
segment length is distinct from the diffusion planning horizon
$H=32$. The $H_{\mathrm{pref}}$-step segments are used only
for preference-model training, whereas the memory bank stores
$H$-step trajectory segments consistent with the diffusion
planning horizon. Since $\mathrm{MLP}_{\psi}$ is applied
independently to each state--action pair,
$H_{\mathrm{pref}}$ specifies only the segment length used
during preference-model training. During diffusion guidance
and evaluation, $R_{\mathrm{pref}}$ is computed over the
trajectory provided at the corresponding stage according to
Equation~(14).

For each environment, 10,000 trajectory pairs are sampled
from the extracted segments. Following the main text, the
rule-derived score $q(\tau)$ is used only to construct pairwise
labels. For a trajectory pair $(\tau_i,\tau_j)$, the label is
assigned as
\begin{equation}
y=
\begin{cases}
1, & q(\tau_j)-q(\tau_i)>\delta,\\
0, & q(\tau_i)-q(\tau_j)>\delta,\\
0.5, & \text{otherwise},
\end{cases}
\qquad
\delta=0.05.
\end{equation}

The preference model consists of two 256-dimensional hidden
layers with ReLU activations. Each environment uses an
independently trained model with AdamW, a learning rate of
$10^{-3}$, a batch size of 32, a weight decay of $10^{-5}$,
and 100 training epochs. The training objective is
\begin{equation}
\mathcal{L}_{\mathrm{pref}}
=
\mathcal{L}_{\mathrm{BCE}}
+
\beta\mathcal{L}_{\mathrm{tie}},
\qquad
\beta=1,
\end{equation}
where $\mathcal{L}_{\mathrm{BCE}}$ learns the pairwise
preference ordering, and $\mathcal{L}_{\mathrm{tie}}$
encourages approximately indifferent trajectory pairs to
receive similar predicted preference rewards.
\section{Appendix c: Computing Infrastructure}
\label{app:computing_infrastructure}

The computing environment used in all experiments is summarized in
Table~\ref{tab:computing_infrastructure}.

\begin{table}[h]
\centering
\small
\caption{Computing infrastructure.}
\label{tab:computing_infrastructure}
\begin{tabular}{lc}
\toprule
Configuration & Setting \\
\midrule
GPU & NVIDIA RTX 3090, 24 GB, $\times 1$ \\
CPU & 14 vCPU, Intel Xeon Gold 6330 @ 2.00 GHz \\
Operating system & Ubuntu 20.04 \\
Python & 3.8.10 \\
PyTorch & 1.11.0+cu113 \\
CUDA & 11.3 \\
\bottomrule
\end{tabular}
\end{table}

\end{document}